%% file: main.tex
\documentclass[10pt,twocolumn,letterpaper]{article}

\usepackage[pagenumbers]{cvpr} 


\usepackage{booktabs}
\usepackage{multirow}
\usepackage{graphicx}
\usepackage{amssymb}
\usepackage[table]{xcolor}
\usepackage{tabularx}
\usepackage{array}
\definecolor{darkgreen}{rgb}{0.0, 0.5, 0.0}
\definecolor{cvprblue}{rgb}{0.21,0.49,0.74}
\usepackage[pagebackref,breaklinks,colorlinks,allcolors=cvprblue]{hyperref}

\title{Cross-Annotation Bootstrapping for \\Weakly Supervised Oriented Object Detection}

\author{
Junyong Jang$^{1}$ \quad Jeonggeun Kim$^{1}$ \quad Hyun-Ho Kim$^{2}$ \quad
Sung-Ho Bae$^{3,\dagger}$ \quad Jaehyup Lee$^{1,\dagger}$ \\
$^{1}$Kyungpook National University \quad
$^{2}$Chungnam National University \quad
$^{3}$Kyung Hee University \\
{\tt\small \{bogwang6, jeonggeun.kim, jaehyuplee\}@knu.ac.kr \quad
kimhh@cnu.ac.kr \quad shbae@khu.ac.kr}
}

\begin{document}
\twocolumn[{
\maketitle
\vspace{-25pt}
\begin{center}
    \centering
      \resizebox{1.0\linewidth}{!}{%
        \includegraphics[height=5cm]{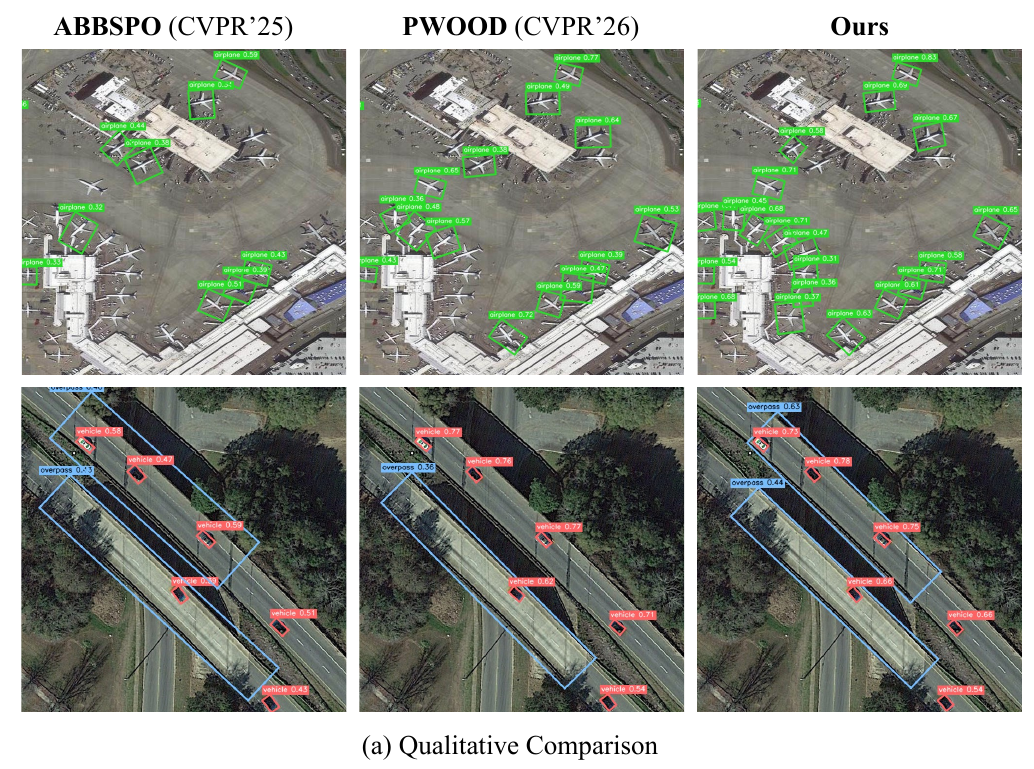}\hspace{2.5mm}%
        \includegraphics[height=5cm]{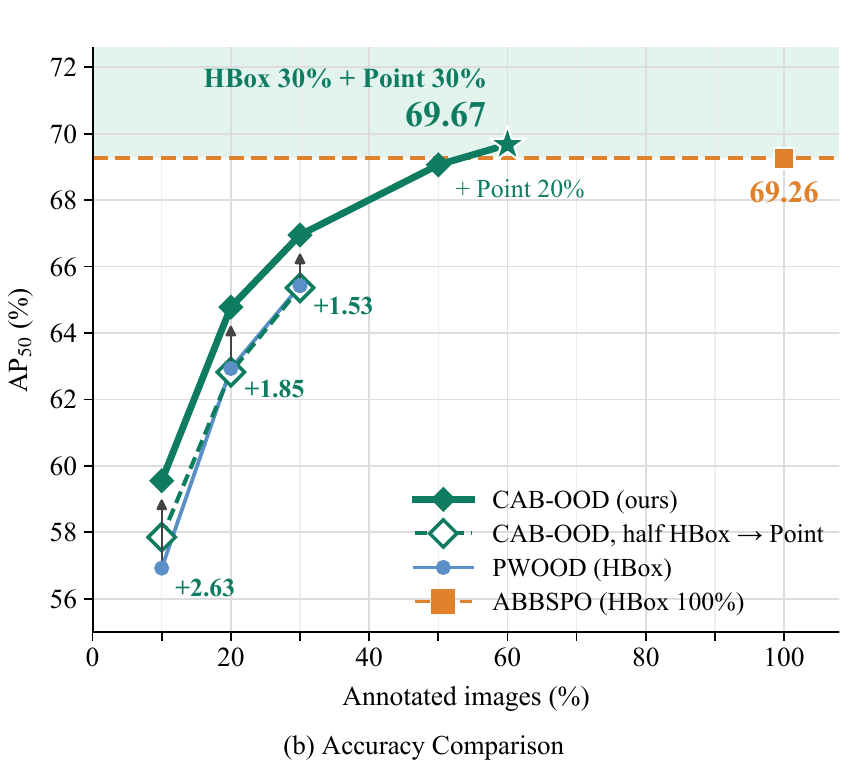}}
    \vspace{-0.5cm}
    \captionof{figure}{(a) Qualitative comparison of our method with partial and full HBox-supervised baselines.
(b) Accuracy comparison on the DOTA-v1.0 validation set: AP$_{50}$ versus annotated training images (\%).
The partial-supervision baseline and our method use  the remaining images as unlabeled data.
Arrows show our gains over the baseline using the same HBox-labeled images.
Hollow diamonds denote our method with equal HBox--point splits among labeled images, and the dashed line marks the full HBox-supervised reference.
With 30\% HBox and 30\% point annotations, our method surpasses this reference with 40\% fewer annotated training images.}
    \label{fig:teaser}
    \vspace{0.0cm}
\end{center}
}]

\begingroup
\renewcommand{\thefootnote}{}
\footnotetext{
    \textsuperscript{$\dagger$}Corresponding authors.
}
\endgroup

\input{sec/0_abstract}    
\input{sec/1_intro}
\input{sec/2_Relatedwork}
\input{sec/3_method}
\input{sec/4_experimental}
\input{sec/5_conclusion}

{
    \small
    \bibliographystyle{ieeenat_fullname}
    \bibliography{main}
}

\appendix
\renewcommand{\thetable}{S\arabic{table}}\setcounter{table}{0}
\renewcommand{\thefigure}{S\arabic{figure}}\setcounter{figure}{0}
\renewcommand{\theequation}{S\arabic{equation}}\setcounter{equation}{0}

\input{sec/supplementary_splits}

\end{document}

%% file: sec/0_abstract.tex
\begin{abstract}
Reducing annotation effort is central to weakly supervised oriented object detection. Horizontal boxes (HBoxes) provide object extents, while points offer a lower-cost alternative lacking spatial extent. Under partial weak supervision, however, point-only learning achieves lower detection accuracy than HBox-supervised learning. To bridge this gap without costly relabeling, we propose Cross-Annotation Bootstrapping for Oriented Object Detection (\textbf{CAB-OOD}), where HBox- and point-supervised learners mutually complement each other across disjointly annotated image sets. An HBox learner and a Point learner share a backbone and are trained jointly on HBox-labeled, point-labeled, and unlabeled images. Each receives complementary supervision: annotated HBox extents provide geometry targets for the Point learner, while point-labeled images extend classification supervision for the HBox learner. A Unified RBox head learns from both learners' pseudo-RBox targets and feeds its predictions back to the Point learner on unlabeled images, forming a bootstrapping loop. On the DOTA-v1.0 validation set, replacing HBoxes with points on half of the labeled images retains accuracy comparable to a recent partial weak-supervision method using only HBoxes at 10\%, 20\%, and 30\% labeled-image coverage. With HBoxes on 30\% of the images and points on a separate 30\%, CAB-OOD reaches 69.67 AP$_{50}$, exceeding a recent full-HBox weakly supervised method at 69.26. Under the same HBox annotation budget, CAB-OOD further gains 1.53--2.63 AP$_{50}$ without additional point annotations.
\end{abstract}

%% file: sec/1_intro.tex
\section{Introduction}
\label{sec:intro}

Oriented object detection (OOD) localizes objects with rotated bounding boxes (RBoxes). In aerial and satellite images, densely packed objects often face different directions, making orientation important for separating their extents~\cite{DOTA,DOTA-Benchmark}. Recent detectors have improved localization in these scenes~\cite{RoI-Transformer,Orientedr-CNN,ReDet}, but their fully supervised training requires detailed RBox annotations for every object. Annotation effort increases as image collections grow~\cite{PointOBB}.

Weakly supervised OOD (WS-OOD) addresses this burden by learning from simpler labels.
Horizontal boxes (HBoxes) specify object extent without orientation~\cite{H2RBox, H2RBox-v2}, while points identify object locations and classes without outlining their boundaries~\cite{Point2RBox,Point2RBox-v3}.
Teacher--student methods further reduce annotation requirements by learning from unlabeled images through pseudo labels~\cite{Soft-Teacher,Unbiased-Teacher,Label-Matching,MultiClue-Consistency,SOOD-PlusPlus,SOOD,Adjacent-Teacher}. PWOOD combines reduced annotation detail with partial labeling, where only a subset of images carries weak annotations, and SPWOOD further extends this setting to sparse object annotations~\cite{PWOOD,SPWOOD}.
On DOTA-v1.0, even when augmented with Point2RBox-v3 modules~\cite{Point2RBox-v3}, point-only PWOOD trails HBox-only PWOOD~\cite{PWOOD} by 6.25--10.71 AP$_{50}$ at 10\%, 20\%, and 30\% labeled-image coverage. In this setting, the lower annotation cost of points is accompanied by a substantial accuracy gap.

This gap matters when heterogeneous annotation formats coexist across image collections. For instance, an HBox-labeled collection may be supplemented with separately point-labeled and unlabeled images.
We consider a setting in which each labeled image patch contains only HBox annotations or only point annotations, while annotation formats differ across image subsets.
Wholly-WOOD~\cite{wholly-wood} unifies diverse annotation formats within a single detector, including instance-level mixtures within a patch.
Our focus is on exchanging complementary supervision between HBox- and point-supervised learners across separately annotated collections, where point-labeled patches contain no annotated HBox extents. This raises a natural question: \emph{Can distinct weak annotation formats complement one another across separately annotated collections?} If so, point annotations could partially replace costly HBox labels or supplement existing collections without relabeling, all while maintaining comparable accuracy.

To answer this question, we introduce Cross-Annotation Bootstrapping for Oriented Object Detection (\textbf{CAB-OOD}), a framework in which an HBox learner and a Point learner are trained jointly on separately annotated HBox and point collections together with unlabeled images.
\textbf{Cross-Annotation Supervision} transfers what each annotation format provides to the other learner.
Observed HBox extents, combined with teacher-predicted orientations, provide geometry targets for the Point learner.
For point-labeled images, the annotated classes supervise HBox classification, while the box predicted by the Point teacher at each annotated point determines which locations are assigned to the object.

\textbf{Unified RBox Bootstrapping} introduces a Unified RBox head that is trained directly on both learners' pseudo-RBox targets under a common rotated detection objective, complementing their respective weakly supervised objectives for geometry estimation.
Its exponential moving average (EMA) teacher provides feedback to the Point learner on unlabeled images.
Updated Point-teacher predictions in turn refresh the spatial label assignments used to supervise HBox classification, forming a bootstrapping loop.
The Unified RBox head serves as an auxiliary training component, while inference uses the EMA HBox head.

\Cref{fig:teaser}(b) shows our results on the DOTA-v1.0 validation set.
Points can replace HBox labels on half of the labeled images with little loss: at 10\%, 20\%, and 30\% labeled-image coverage, an equal HBox--point split yields accuracy at most 0.11 AP$_{50}$ below HBox-only PWOOD, with half as many HBox-labeled images.
Points can also extend an existing HBox collection: with HBoxes on 30\% of the training images and points on a separate 30\%, CAB-OOD achieves 69.67 AP$_{50}$, surpassing the full-HBox ABBSPO~\cite{ABBSPO} at 69.26 AP$_{50}$ with 40\% fewer annotated images.
Even without additional point annotations, CAB-OOD improves over PWOOD by 1.53--2.63 AP$_{50}$ using the same HBox annotations. Our contributions are as follows:
\begin{itemize}
    \item We propose \textbf{CAB-OOD}, a framework that jointly learns from separately annotated HBox and point collections together with unlabeled images, with one annotation format per labeled patch and no relabeling. Its \textbf{Cross-Annotation Supervision} transfers HBox-constrained geometry to the Point learner and point-derived classification supervision to the HBox learner.

    \item We introduce \textbf{Unified RBox Bootstrapping} to integrate both learners' pseudo-RBox targets in a Unified RBox head. Its EMA teacher provides feedback to the Point learner on unlabeled images, and updated Point-teacher predictions refresh the spatial label assignments for HBox classification.

    \item Experiments on the DOTA benchmarks and DIOR-R demonstrate the effectiveness of CAB-OOD. On the DOTA-v1.0 validation set, it closely matches HBox-only PWOOD with half as many HBox-labeled images, surpasses the ABBSPO reference trained with HBox annotations on all training images while using only 30\% HBox-labeled and 30\% point-labeled images, and improves over PWOOD without additional point annotations.
\end{itemize}

%% file: sec/2_Relatedwork.tex
\section{Related Work}
\label{sec:relatedwork}
\subsection{Oriented Object Detection}
Fully supervised OOD learns object location, extent, and orientation from RBox annotations. Feature alignment, oriented proposals, and rotation-equivariant representations account for object orientation in detection features~\cite{RoI-Transformer,Orientedr-CNN,ReDet}. Gaussian box representations and phase-shifting coding improve box regression and angle prediction~\cite{GWD,PSC}. These advances rely on RBox annotations, which are labor-intensive to collect. To cut this cost, weakly supervised OOD replaces RBoxes with cheaper HBoxes or points.

\subsection{Weakly Supervised OOD}
\noindent\textbf{HBox supervision.}
HBox-supervised detectors use annotated horizontal extents to learn object geometry without orientation labels~\cite{H2RBox,H2RBox-v2,ABBSPO,BGHR}. H2RBox and H2RBox-v2 exploit geometric relations across transformed views. ABBSPO adjusts the scales of annotated boxes and uses object symmetry to supervise orientation. GradOrient~\cite{gradorient} derives pseudo-angle labels from image gradients to supply the orientation supervision that HBox annotations lack. %

\noindent\textbf{Point supervision.}
Point-supervised OOD estimates object extent and orientation from annotated locations~\cite{p2rbox,PointOBB,Point2RBox,Point2RBox-v2,PointOBB-v2,Point2RBox-v3,PointOBB-v3}. Existing methods use proposal distributions, spatial relations, and pseudo-label refinement to estimate this geometry. Segmentation and spatial-map cues provide further shape constraints~\cite{p2rbox,pointsam,SSP}. Point2RBox-v3~\cite{Point2RBox-v3} self-bootstraps from points through pseudo-label refinement and progressive assignment.

\noindent\textbf{Mixed-label supervision.}
Wholly-WOOD~\cite{wholly-wood} unifies point, HBox, and RBox supervision in a single detector, including instance-level mixtures within a patch. In partial weak supervision, PWOOD~\cite{PWOOD} and SPWOOD~\cite{SPWOOD} also evaluate mixed annotation formats. We focus on a setting in which HBox and point annotations are provided on disjoint image subsets. To leverage both annotation types in this setting, our method exchanges supervision between the HBox and Point learners across these subsets.

\subsection{Semi-Supervised and Partial WS-OOD}
The methods above weaken the supervision per object but still require every image to be annotated. Semi-supervised and partial weakly supervised OOD reduce annotation along a second axis: the proportion of labeled images.

\noindent\textbf{Semi-supervised OOD.}
Teacher--student detectors use pseudo labels to learn from unlabeled images~\cite{Dense-teacher,Ambiguity-Resistant-Learning}. Semi-supervised OOD adapts this approach to handle rotation consistency and geometric ambiguity while retaining an RBox-labeled subset~\cite{SOOD,SOOD-PlusPlus,MultiClue-Consistency}. Relational Matching~\cite{Relational-Matching} combines RBox- and point-labeled collections.

\noindent\textbf{Partial weak supervision.}
PWOOD~\cite{PWOOD} combines weakly annotated and unlabeled images, showing that HBox supervision can achieve accuracy comparable to an RBox-based semi-supervised baseline at the same labeled-image coverage.
SPWOOD~\cite{SPWOOD} further reduces annotation requirements by allowing only a subset of objects in the labeled images to be annotated.
Despite these advances, their reported point-supervised results remain substantially below their HBox-supervised counterparts.

\noindent\textbf{Position of Our Work.}
CAB-OOD jointly learns from separately annotated HBox and point collections alongside unlabeled images.
To exploit their complementary information, it transfers HBox-constrained geometry to the Point learner and point-derived classification supervision to the HBox learner.
Note that this supervision exchange allows points to partially replace HBox annotations or supplement an existing HBox-labeled collection.

%% file: sec/3_method.tex
\section{Method}
\label{sec:method}
\subsection{Overall Pipeline}
\label{sec:baseline}

\begin{figure*}[t]
\centering
\includegraphics[width=\textwidth]{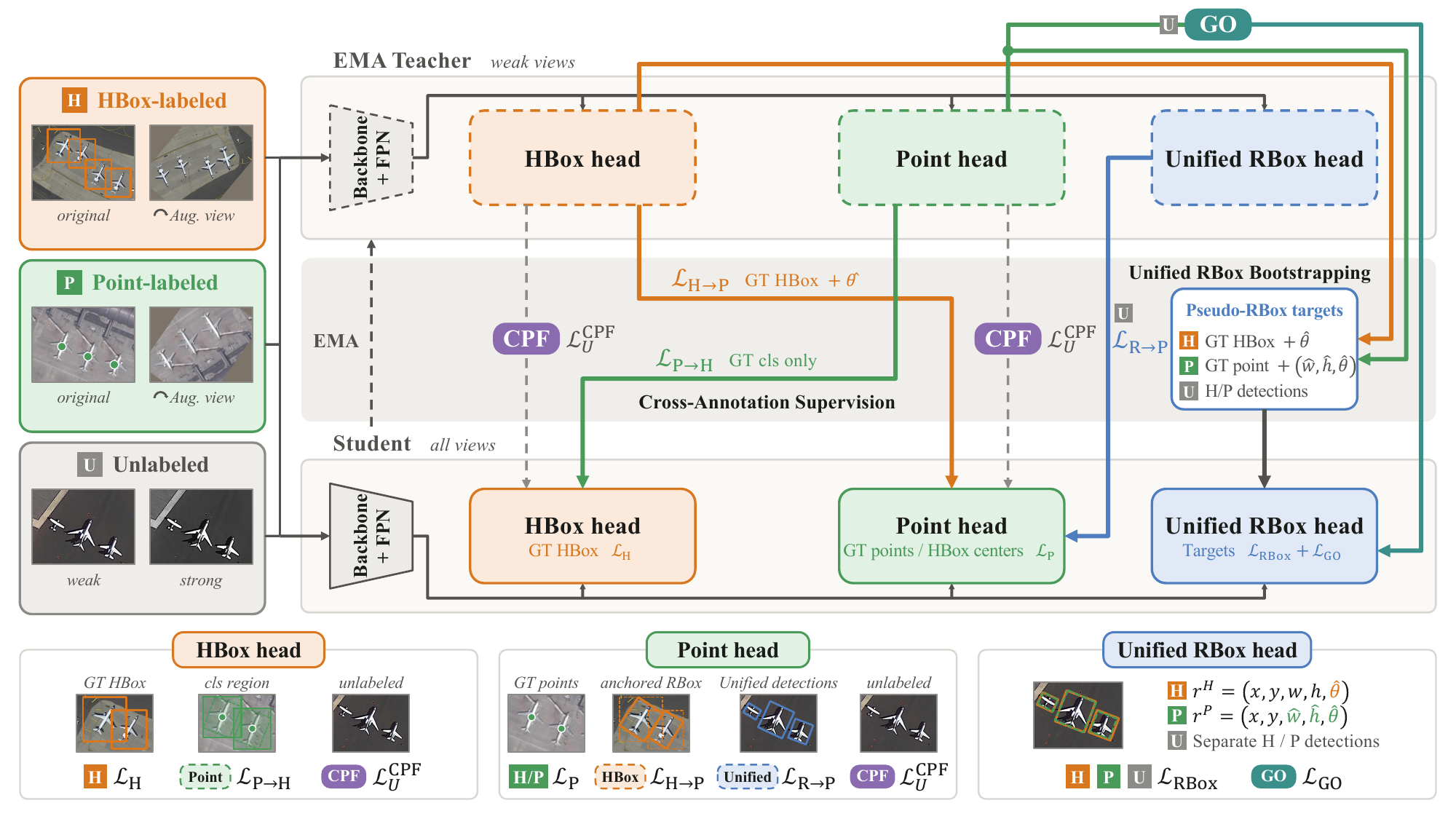}
\vspace{-0.5cm}
\caption{Overview and head-wise training of CAB-OOD. The upper diagram illustrates the shared-backbone EMA teacher--student framework, where orange and green paths transfer HBox-anchored geometry and point-derived classification supervision, respectively. The Unified RBox head learns from pseudo-RBox targets and returns predictions to the Point head on unlabeled images. The lower panels summarize each head's learning signals: $\mathcal L_P$ uses annotated points and HBox centers, purple CPF paths supply the HBox and Point contributions to $\mathcal L_U^{\mathrm{CPF}}$, and GO provides $\mathcal L_{\mathrm{GO}}$. Target and loss notation follow \cref{sec:method}.}
\vspace{-0.2cm}
\label{fig:overview}
\end{figure*}

CAB-OOD jointly trains three heads (an HBox learner, a Point learner, and a Unified RBox head) within the PWOOD teacher--student framework~\cite{PWOOD}. Training uses disjoint HBox-labeled (H), point-labeled (P), and unlabeled (U) image subsets, with each labeled image carrying a single format. As shown in \cref{fig:overview}, the three heads share a backbone and feature pyramid network~\cite{FPN}, with H2RBox-v2~\cite{H2RBox-v2} and Point2RBox-v3~\cite{Point2RBox-v3} as the HBox and Point learners, respectively. An EMA teacher holding the same three heads, referred to as the HBox, Point, and Unified teachers, produces pseudo labels for the student. Following the learners' self-supervised consistency objectives, each labeled image is paired with a geometrically transformed view. For unlabeled images, the teacher takes a weakly augmented view, whereas the student processes a strongly augmented view along with its geometrically transformed counterpart.

For the Point learner, we derive point labels from HBox centers and classes, while keeping the HBoxes for HBox supervision and RBox target construction. In HBox-only experiments, these images are reused in the point-input stream, so point-to-HBox supervision remains active. Let $\mathcal{L}_{H}$ and $\mathcal{L}_{P}$ denote the labeled losses for the HBox and Point learners, respectively. On unlabeled images, each learner uses pseudo labels from its corresponding teacher, selected via class-agnostic pseudo-label filtering (CPF)~\cite{PWOOD}, forming $\mathcal{L}_{U}^{\mathrm{CPF}}$.

Beyond these baselines, supervision flows along three paths (\cref{tab:loss_summary}). HBox-guided geometry supervises the Point learner, and point annotations provide classification targets for the HBox learner (\cref{sec:cross}). A Unified RBox head learns from both learners' RBox targets and returns predictions to the Point learner (\cref{sec:pseudo}).

\begin{table}[!tb]
    \centering
    \setlength{\tabcolsep}{3.5pt}
    \renewcommand{\arraystretch}{1.15}
    \footnotesize
    \renewcommand{\tabularxcolumn}[1]{>{\raggedright\arraybackslash}m{#1}}
    \caption{Supervision paths in the default CAB-OOD setting, grouped by their roles in training. H, P, and U denote HBox-labeled, point-labeled, and unlabeled images; $r^{H}$ and $r^{P}$ are the HBox-anchored and point-anchored RBoxes (\cref{sec:cross}).}
    \vspace{-4pt}
    \begin{tabularx}{\columnwidth}{@{} l c c X @{}}
        \toprule
        Loss & Head & Images & Target source \\
        \midrule
        \multicolumn{4}{@{}l}{\textit{Baseline objectives}} \\
        \addlinespace[2pt]
        $\mathcal{L}_{H}$ & HBox & H & GT HBoxes \\
        \addlinespace[2pt]
        $\mathcal{L}_{P}$ & Point & H, P & GT points (P); HBox centers and classes (H) \\
        \addlinespace[2pt]
        $\mathcal{L}_{U}^{\mathrm{CPF}}$ & HBox, Point & U & CPF-filtered pseudo labels from each learner's teacher \\
        \midrule
        \multicolumn{4}{@{}l}{\textit{Cross-Annotation Supervision}} \\
        \addlinespace[2pt]
        $\mathcal{L}_{H\rightarrow P}$ & Point & H & $r^{H}$: GT HBox extent + HBox-teacher orientation \\
        \addlinespace[2pt]
        $\mathcal{L}_{P\rightarrow H}$ & HBox & P & GT class; positives assigned via $r^{P}$ (GT point + Point-teacher shape) \\
        \midrule
        \multicolumn{4}{@{}l}{\textit{Unified RBox Bootstrapping}} \\
        \addlinespace[2pt]
        $\mathcal{L}_{\mathrm{RBox}}$ & Unified & H, P, U & $r^{H}$ (H), $r^{P}$ (P); each teacher's pseudo-RBoxes (U) \\
        \addlinespace[2pt]
        $\mathcal{L}_{\mathrm{GO}}$ & Unified & U & Image-gradient pseudo-angles within the Point teacher's pseudo-RBoxes \\
        \addlinespace[2pt]
        $\mathcal{L}_{R\rightarrow P}$ & Point & U & Unified-teacher detections (positive locations only) \\
        \bottomrule
    \end{tabularx}
    \label{tab:loss_summary}
\end{table}

\subsection{Cross-Annotation Supervision}
\label{sec:cross}

Cross-Annotation Supervision combines ground-truth annotations with teacher-predicted geometry: orientation on HBox-labeled images, and object shape for label assignment on point-labeled images. Throughout, superscripts $H$ and $P$ mark targets built from HBox and point annotations, and hats mark teacher-predicted values.

\paragraph{HBox-to-Point geometry.}
An HBox fixes an object's extent but not its orientation, whereas the Point learner must infer both from a single point. We therefore convert each HBox into an RBox target for the Point learner, taking the missing orientation from the HBox teacher. Given an HBox annotation $(x, y, \bar{w}, \bar{h})$, we take the HBox-teacher orientation $\hat{\theta}$ from the prediction at the assigned location nearest the box center and construct the HBox-anchored RBox $r^{H} = (x, y, w, h, \hat{\theta})$. Its side lengths are related to the observed horizontal extent by
\begin{equation}
\begin{aligned}
\bar{w} &= w|\cos\hat{\theta}| + h|\sin\hat{\theta}|,\\
\bar{h} &= w|\sin\hat{\theta}| + h|\cos\hat{\theta}|.
\end{aligned}
\label{eq:enclose}
\end{equation}
We recover $(w, h)$ by inverting \cref{eq:enclose}. For near-diagonal orientations, where this inversion becomes ill-conditioned, we instead preserve the teacher-predicted aspect ratio and fit its scale to $\bar{w}$ and $\bar{h}$. If the resulting side lengths are invalid, we fall back
to the original HBox with zero rotation.

For HBox-labeled instances, $r^{H}$ replaces the Point learner's self-estimated box during label assignment and directly supervises shape and orientation via the covariance term of the Gaussian Wasserstein distance~\cite{GWD}, excluding its center term:
\begin{equation}
\mathcal{L}_{H\rightarrow P} = \mathcal{L}^{\mathrm{shape}}_{\mathrm{GWD}}\left(r, r^{H}\right),
\label{eq:h2p}
\end{equation}
where $r$ denotes the matched Point-head prediction.

\paragraph{Point-to-HBox classification.}
While a point annotation lacks object extent, pairing it with the Point teacher's predicted shape defines a spatial region for supervising HBox classification. For each annotated point $(x, y)$ with class $c$, we take the Point-teacher prediction at that location from the FPN level with the highest score for $c$ and anchor its shape at $(x, y)$, forming the point-anchored RBox $r^{P} = (x, y, \hat{w}, \hat{h}, \hat{\theta})$. Its axis-aligned enclosure (\cref{eq:enclose}) is passed to the HBox learner's label-assignment rule to identify positive locations, and the HBox head is trained with a focal classification loss:
\begin{equation}
\mathcal{L}_{P\rightarrow H} = \mathcal{L}_{\mathrm{focal}}\left(p, y^{P}\right),
\label{eq:p2h}
\end{equation}
where $p$ denotes the HBox head's class prediction, and $y^{P}$ assigns $c$ to positive locations and background elsewhere. Because $r^{P}$ is a teacher estimate rather than a ground-truth annotation, the HBox learner uses it solely for label assignment without box regression.

\subsection{Unified RBox Bootstrapping}
\label{sec:pseudo}

Cross-Annotation Supervision transfers complementary supervision between the two learners, yet each still learns geometry through its own weakly supervised objective. We therefore introduce a Unified RBox head that learns directly from RBox targets derived from both learners.

\paragraph{Pseudo-RBox targets.}
On labeled images, the Unified RBox head uses the HBox-anchored RBoxes $r^{H}$ and the point-anchored RBoxes $r^{P}$ from \cref{sec:cross}. On unlabeled images, the HBox and Point teachers independently generate pseudo-RBoxes, each filtered by confidence and rotated non-maximum suppression (NMS). Labeled targets supervise the original image view, whereas pseudo-RBoxes are mapped to the student views.

\paragraph{Unified RBox learning.}
We employ a rotated adaptation of FCOS~\cite{FCOS} to learn classification and localization from these targets:
\begin{equation}
\mathcal{L}_{\mathrm{RBox}} = \mathcal{L}_{\mathrm{cls}} + \mathcal{L}_{\mathrm{reg}} + \mathcal{L}_{\mathrm{ctr}},
\label{eq:rbox}
\end{equation}
where the terms denote focal classification, rotated-box IoU regression, and centerness losses, respectively.

On unlabeled images, the two teachers' pseudo-RBoxes may differ. We neither merge nor match them: $\mathcal{L}_{\mathrm{RBox}}$ is computed separately for each teacher's set and summed, so the Unified head learns from both while neither learner is trained on the other teacher's pseudo-RBoxes. We also add a gradient-guided orientation (GO) loss~\cite{gradorient}, $\mathcal{L}_{\mathrm{GO}}$, to refine the Unified head's orientation, applying image-gradient pseudo-angles only within the Point teacher's pseudo-RBoxes where the predicted angle agrees with them within $\tau_{\mathrm{GO}}$ modulo $90^\circ$.

\paragraph{Bootstrapping to the Point learner.}
Because point annotations lack geometric extent, we use Unified-teacher detections as additional RBox supervision for the Point learner on unlabeled images. At positive locations selected by the Point learner's label-assignment rule, we apply a confidence-weighted feedback loss $\mathcal{L}_{R\rightarrow P}$ that combines soft-target classification and rotated-box IoU regression. Restricting this loss to positive locations avoids treating objects missed by the Unified teacher as background. Updated Point-teacher predictions then refresh the Point-to-HBox assignments, closing the bootstrapping loop. The exact feedback loss and target-assignment details are provided in Sec.~\ref{sec:supp_targets}.

\subsection{Total Loss}
The CAB-OOD objective is
\begin{equation}
\begin{aligned}
\mathcal{L} = {} & \underbrace{\mathcal{L}_{H} + \mathcal{L}_{P} + \mathcal{L}_{U}^{\mathrm{CPF}}}_{\text{baseline objectives}}
+ \underbrace{\lambda_{H\rightarrow P}\mathcal{L}_{H\rightarrow P} + \lambda_{P\rightarrow H}\mathcal{L}_{P\rightarrow H}}_{\text{cross-annotation supervision}} \\
& + \underbrace{\lambda_{\mathrm{RBox}}\mathcal{L}_{\mathrm{RBox}} + \lambda_{\mathrm{GO}}\mathcal{L}_{\mathrm{GO}} + \lambda_{R\rightarrow P}\mathcal{L}_{R\rightarrow P}}_{\text{unified RBox bootstrapping}}.
\end{aligned}
\end{equation}
We use $\lambda_{H\rightarrow P} = 5$, $\lambda_{P\rightarrow H} = \lambda_{\mathrm{RBox}} = \lambda_{R\rightarrow P} = 0.5$, and $\lambda_{\mathrm{GO}} = 10$. The schedule is given in~\cref{sec:setup}.

%% file: sec/4_experimental.tex
\section{Experiments}
\label{sec:experiments}
\begin{figure*}[tbp]
\centering
\includegraphics[width=\textwidth]{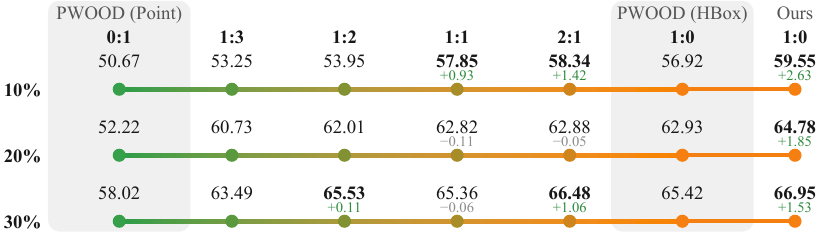}
\caption{AP$_{50}$ for HBox--point allocations on the DOTA-v1.0 validation set. Rows specify the labeled training fraction, and columns specify the HBox:point ratio within that subset. Shaded columns show point-only PWOOD augmented with Point2RBox-v3 modules~\cite{Point2RBox-v3} and HBox-only PWOOD~\cite{PWOOD}.
All other columns are ours. Small numbers give the difference from PWOOD (HBox) at the same coverage, and bold marks results above it. CAB-OOD (HBox) derives point annotations from the centers and class labels of the annotated HBoxes.}
\vspace{-0.1cm}
\label{fig:quantitative}
\end{figure*}

\begin{table*}[t]
\centering
\renewcommand{\arraystretch}{1.05}
\setlength{\tabcolsep}{6pt}
\caption{
AP$_{50}$ on DOTA validation sets and DIOR-R test set.
$\mathcal S_R$, $\mathcal S_H$, and $\mathcal S_P$ denote RBox, HBox, and point supervision; $\mathcal S_S$ and $\mathcal S_{PW}$ denote semi-supervised and partial weak supervision.
Baselines are taken from~\cite{PWOOD,Point2RBox-v3}; $\dagger$ denotes point-only PWOOD with PLA and PGDM from~\cite{Point2RBox-v3}.
Percentages are relative to all training images. CAB-OOD (HBox + Point) splits labeled images equally between both formats; CAB-OOD (HBox) derives points from annotated HBox centers and class labels.
}
\vspace{-0.2cm}
\resizebox{\textwidth}{!}{%
\begin{tabular}{c|c|l|ccc|cccc}
\toprule
\multirow{2}{*}{Labeled (\%)} & \multirow{2}{*}{Task} & \multirow{2}{*}{Methods} & \multirow{2}{*}{RBox} & \multirow{2}{*}{HBox} & \multirow{2}{*}{Point} & \multirow{2}{*}{DOTA-v1.0} & \multirow{2}{*}{DOTA-v1.5} & \multirow{2}{*}{DOTA-v2.0} & \multirow{2}{*}{DIOR-R} \\
& & & & & & & & & \\
\midrule

\multirow{7}{*}{\rotatebox[origin=c]{90}{\textbf{20\%}}}
& $\mathcal{S}_{H}$
& H2RBox-v2~\cite{H2RBox-v2}
& 0 & 20 & 0
& 54.38 & 49.01 & 28.56 & 51.33 \\
\cmidrule{2-10}

& $\mathcal{S}_{P}$
& Point2RBox-v2~\cite{Point2RBox-v2}
& 0 & 0 & 20
& 40.39 & 36.03 & 16.74 & 32.81 \\
\cmidrule{2-10}

& $\mathcal{S}_{S}$
& Vanilla baseline~\cite{PWOOD}
& 20 & 0 & 0
& 62.82 & 58.28 & 34.03 & 57.07 \\
\cmidrule{2-10}

& \multirow{4}{*}{\rotatebox[origin=c]{90}{$\mathcal{S}_{PW}$}}
& PWOOD (Point)~\cite{PWOOD}
& 0 & 0 & 20
& 45.01 & 41.54 & 18.49 & 35.17 \\

& 
& PWOOD$^\dagger$ (Point)~\cite{Point2RBox-v3}
& 0 & 0 & 20
& 52.22 & 47.05 & -- & -- \\

& 
& \cellcolor{gray!15}\textbf{CAB-OOD (HBox + Point)}
& \cellcolor{gray!15}0 & \cellcolor{gray!15}10 & \cellcolor{gray!15}10
& \cellcolor{gray!15}62.82{\scriptsize \,(-0.11)} & \cellcolor{gray!15}58.18{\scriptsize \,(-1.18)} & \cellcolor{gray!15}35.32{\scriptsize \,(-1.07)} & \cellcolor{gray!15}57.09{\scriptsize \,(-0.80)} \\

& 
& PWOOD (HBox)~\cite{PWOOD}
& 0 & 20 & 0
& 62.93 & 59.36 & 36.39 & 57.89 \\

& 
& \cellcolor{gray!15}\textbf{CAB-OOD (HBox)}
& \cellcolor{gray!15}0 & \cellcolor{gray!15}20 & \cellcolor{gray!15}0
& \cellcolor{gray!15} \textbf{64.78}{\scriptsize \,\textcolor{darkgreen}{(+1.85)}}
 & \cellcolor{gray!15} \textbf{59.68}{\scriptsize \,\textcolor{darkgreen}{(+0.32)}}
 & \cellcolor{gray!15} \textbf{38.07}{\scriptsize \,\textcolor{darkgreen}{(+1.68)}}
 & \cellcolor{gray!15} \textbf{60.45}{\scriptsize \,\textcolor{darkgreen}{(+2.56)}} \\
 
\midrule
\midrule

\multirow{7}{*}{\rotatebox[origin=c]{90}{\textbf{30\%}}}
& $\mathcal{S}_{H}$
& H2RBox-v2~\cite{H2RBox-v2}
& 0 & 30 & 0
& 58.65 & 55.19 & 31.73 & 53.45 \\
\cmidrule{2-10}

& $\mathcal{S}_{P}$
& Point2RBox-v2~\cite{Point2RBox-v2}
& 0 & 0 & 30
& 45.09 & 38.30 & 16.62 & 33.07 \\
\cmidrule{2-10}

& $\mathcal{S}_{S}$
& Vanilla baseline~\cite{PWOOD}
& 30 & 0 & 0
& 64.97 & 61.00 & 37.30 & 60.25 \\
\cmidrule{2-10}

& \multirow{4}{*}{\rotatebox[origin=c]{90}{$\mathcal{S}_{PW}$}}
& PWOOD (Point)~\cite{PWOOD}
& 0 & 0 & 30
& 49.12 & 43.02 & 23.85 & 36.44 \\

& 
& PWOOD$^\dagger$ (Point)~\cite{Point2RBox-v3}
& 0 & 0 & 30
& 58.02 & 50.51 & -- & -- \\

& 
& \cellcolor{gray!15}\textbf{CAB-OOD (HBox + Point)}
& \cellcolor{gray!15}0 & \cellcolor{gray!15}15 & \cellcolor{gray!15}15
& \cellcolor{gray!15}65.36{\scriptsize \,(-0.06)} & \cellcolor{gray!15}60.72{\scriptsize \,(-0.86)} & \cellcolor{gray!15}\textbf{41.24}{\scriptsize \,\textcolor{darkgreen}{(+0.97)}}
 & \cellcolor{gray!15}59.78{\scriptsize \,(-0.64)} \\

& 
& PWOOD (HBox)~\cite{PWOOD}
& 0 & 30 & 0
& 65.42 & 61.58 & 40.27 & 60.42 \\

& 
& \cellcolor{gray!15}\textbf{CAB-OOD (HBox)}
& \cellcolor{gray!15}0 & \cellcolor{gray!15}30 & \cellcolor{gray!15}0
& \cellcolor{gray!15} \textbf{66.95}{\scriptsize \,\textcolor{darkgreen}{(+1.53)}}
 & \cellcolor{gray!15} \textbf{62.51}{\scriptsize \,\textcolor{darkgreen}{(+0.93)}}
 & \cellcolor{gray!15} 40.77{\scriptsize \,\textcolor{darkgreen}{(+0.50)}}
 & \cellcolor{gray!15} \textbf{62.24}{\scriptsize \,\textcolor{darkgreen}{(+1.82)}} \\ 

\bottomrule
\end{tabular}
}
\vspace{-0.1cm}
\label{tab:main}
\end{table*}

\begin{table*}[t]
\centering
\renewcommand{\arraystretch}{1.05}
\setlength{\tabcolsep}{6pt}
\vspace{-0.1cm}
\caption{
Per-class AP$_{50}$ on the DOTA-v1.0 test set. Supervision notation follows~\cref{tab:main}. $^{\ddagger}$: trained on the train set only; others use
the train and validation sets. $^{*}$: training images labeled, validation
images unlabeled. Results for other methods are taken from~\cite{PWOOD,Point2RBox-v3}.
}
\vspace{-0.1cm}
\resizebox{\textwidth}{!}{%
\begin{tabular}{l|l|ccccccccccccccc|c}
\toprule
& Methods
& PL & BD & BR & GTF & SV & LV & SH & TC
& BC & ST & SBF & RA & HA & SP & HC
& AP$_{50}$ \\
\midrule

\multirow{5}{*}{\rotatebox[origin=c]{90}{$\mathcal{S}_{R}$}}
& RepPoints~\cite{reppoints}
& 86.7 & 81.1 & 41.6 & 62.0 & 76.2 & 56.3 & 75.7 & 90.7
& 80.8 & 85.3 & 63.3 & 66.6 & 59.1 & 67.6 & 33.7
& 68.45 \\

& RetinaNet~\cite{RotatedRetinaNet}
& 88.2 & 77.0 & 45.0 & 69.4 & 71.5 & 59.0 & 74.5 & 90.8
& 84.9 & 79.3 & 57.3 & 64.7 & 62.7 & 66.5 & 39.6
& 68.69 \\

& GWD~\cite{GWD}
& 89.3 & 75.4 & 47.8 & 61.9 & 79.5 & 73.8 & 86.1 & 90.9
& 84.5 & 79.4 & 55.9 & 59.7 & 63.2 & 71.0 & 45.4
& 71.66 \\

& FCOS~\cite{FCOS}
& 89.1 & 76.9 & 50.1 & 63.2 & 79.8 & 79.8 & 87.1 & 90.4
& 80.8 & 84.6 & 59.7 & 66.3 & 65.8 & 71.3 & 41.7
& 72.44 \\

& S$^2$A-Net~\cite{s2a-net}
& 89.2 & 83.0 & 52.5 & 74.6 & 78.8 & 79.2 & 87.5 & 90.9
& 84.9 & 84.8 & 61.9 & 68.0 & 70.7 & 71.4 & 59.8
& 75.81 \\

\midrule

\multirow{4}{*}{\rotatebox[origin=c]{90}{$\mathcal{S}_{H}$}}
& H2RBox~\cite{H2RBox}
& 88.5 & 73.5 & 40.8 & 56.9 & 77.5 & 65.4 & 77.9 & 90.9
& 83.2 & 85.3 & 55.3 & 62.9 & 52.4 & 63.6 & 43.3
& 67.82 \\

& EIE-Det~\cite{eie}
& 87.7 & 70.2 & 41.5 & 60.5 & 80.7 & 76.3 & 86.3 & 90.9
& 82.6 & 84.7 & 53.1 & 64.5 & 58.1 & 70.4 & 43.8
& 70.10 \\

& H2RBox-v2$^{\ddagger}$~\cite{H2RBox-v2}
& 88.9 & 70.7 & 47.1 & 60.5 & 79.7 & 73.6 & 87.4 & 90.9
& 82.3 & 75.5 & 60.3 & 64.3 & 64.1 & 68.4 & 40.7
& 70.30 \\

& H2RBox-v2~\cite{H2RBox-v2}
& 89.1 & 74.6 & 47.5 & 59.8 & 80.7 & 73.1 & 87.8 & 90.9
& 85.6 & 74.1 & 60.7 & 61.7 & 65.8 & 71.8 & 56.0
& 71.96 \\

\midrule

\multirow{3}{*}{\rotatebox[origin=c]{90}{$\mathcal{S}_{P}$}}
& Point2RBox~\cite{Point2RBox}
& 62.9 & 64.3 & 14.4 & 35.0 & 28.2 & 38.9 & 33.3 & 25.2
& 2.2 & 44.5 & 3.4 & 48.1 & 25.9 & 45.0 & 22.6
& 34.07 \\

& Point2RBox-v2$^{\ddagger}$~\cite{Point2RBox-v2}
& 77.9 & 51.6 & 7.5 & 35.3 & 69.6 & 58.5 & 75.1 & 88.3
& 57.6 & 73.1 & 12.3 & 34.1 & 29.6 & 47.2 & 17.8
& 49.04 \\

& Point2RBox-v2~\cite{Point2RBox-v2}
& 78.4 & 52.7 & 8.3 & 40.9 & 71.0 & 60.5 & 74.7 & 88.7
& 65.5 & 72.1 & 24.4 & 26.1 & 30.1 & 50.7 & 21.0
& 51.00 \\

& Point2RBox-v3~\cite{Point2RBox-v3}
& 86.5 & 53.4 & 35.7 & 37.5 & 78.8 & 75.3 & 86.3 & 86.6
& 66.0 & 80.2 & 29.7 & 49.9 & 36.7 & 59.1 & 32.5
& 59.61 \\

\midrule

\multirow{2}{*}{\rotatebox[origin=c]{90}{$\mathcal{S}_{S}$}}
& MCL$^{*}$~\cite{MultiClue-Consistency}
& 88.5 & 79.6 & 46.0 & 65.1 & 80.4 & 81.9 & 87.7 & 90.9
& 78.5 & 85.6 & 57.0 & 68.3 & 66.5 & 74.1 & 54.6
& 73.64 \\

& Vanilla baseline$^{*}$~\cite{PWOOD}
& 88.5 & 72.9 & 42.4 & 56.3 & 78.4 & 80.3 & 87.2 & 90.8
& 78.3 & 84.1 & 55.4 & 59.8 & 70.7 & 73.7 & 43.3
& 70.80 \\

\midrule

\multirow{3}{*}{\rotatebox[origin=c]{90}{$\mathcal{S}_{PW}$}}
& PWOOD (Point)$^{*}$~\cite{PWOOD}
& 79.0 & 60.8 & 14.6 & 38.5 & 70.9 & 66.5 & 73.5 & 86.5
& 69.8 & 74.3 & 29.1 & 13.6 & 33.7 & 59.2 & 33.8
& 53.59 \\

& PWOOD (HBox)$^{*}$~\cite{PWOOD}
& 89.0 & 69.3 & 49.7 & 50.6 & 79.3 & 74.4 & 86.2 & 90.9
& 81.9 & 85.2 & 56.2 & 65.1 & 69.1 & 75.8 & 53.4
& 71.74 \\

& \cellcolor{gray!15}\textbf{CAB-OOD (HBox + Point)}$^{*}$
& \cellcolor{gray!15}89.1 & \cellcolor{gray!15}64.7 & \cellcolor{gray!15}45.5 & \cellcolor{gray!15}52.2 & \cellcolor{gray!15}79.3 & \cellcolor{gray!15}75.9 & \cellcolor{gray!15}86.0 & \cellcolor{gray!15}90.8
& \cellcolor{gray!15}80.1 & \cellcolor{gray!15}86.2 & \cellcolor{gray!15}62.8 & \cellcolor{gray!15}58.2 & \cellcolor{gray!15}64.7 & \cellcolor{gray!15}69.9 & \cellcolor{gray!15}46.4
& \cellcolor{gray!15}70.12 \\

\bottomrule
\end{tabular}
}
\label{tab:dota_test}
\end{table*}

\begin{table}[!tb]
\centering
\small
\setlength{\tabcolsep}{3pt}
\renewcommand{\arraystretch}{1.05}
\vspace{-0.1cm}
\caption{
Mean and sample standard deviation of AP$_{50}$ on the
DOTA-v1.0 test set over five runs for each method.
$\dagger$ denotes our reproduction of PWOOD.
All models are trained on the labeled training set and
unlabeled validation set. For each run, the checkpoint
with the highest validation AP$_{50}$ is evaluated on
the test set.}
\vspace{-0.2cm}
\begin{tabular*}{\columnwidth}{@{\extracolsep{\fill}}lrrrr@{}}
\toprule
Method & H (\%) & P (\%) & Mean AP$_{50}$ & Std. \\
\midrule
PWOOD$^\dagger$ (HBox)  & 100 &  0 & 71.06 & 0.40 \\
\textbf{CAB-OOD}  &  50 & 50 & 69.81 & 0.37 \\
\bottomrule
\end{tabular*}
\label{tab:repeatability}
\end{table}

\subsection{Experimental Setup}
\label{sec:setup}
\textbf{Datasets.}
We evaluate on DOTA-v1.0, DOTA-v1.5, DOTA-v2.0~\cite{DOTA,DOTA-Benchmark}, and DIOR-R~\cite{DIOR}, which contain 15, 16, 18, and 20 categories, respectively. For the partial-annotation comparisons, the combined HBox and point subsets match the released PWOOD labeled-image lists. Detailed split rules, image and patch counts, and evaluation subsets are provided in Sec.~\ref{sec:supp_data}. 

\noindent\textbf{Implementation Details.}
We implement CAB-OOD in MMRotate~\cite{mmrotate} with a ResNet-50~\cite{resnet} backbone and FPN~\cite{FPN}. Models are trained for 120k iterations using AdamW~\cite{adamw} with a learning rate of $10^{-4}$ and a weight decay of $0.05$. We build on PWOOD~\cite{PWOOD} and incorporate two modules from Point2RBox-v3~\cite{Point2RBox-v3} into the Point learner: the prior-guided dynamic mask loss (PGDM), which uses MobileSAM~\cite{MobileSAM} masks, and progressive label assignment (PLA). By default, Cross-Annotation Supervision and Unified RBox learning start at 12.8k iterations, and $\mathcal{L}_{R\to P}$ feedback begins at 32k. We set $\tau_{\mathrm{GO}}=4^\circ$.

\subsection{Main Results}
\noindent\textbf{Inference Protocol.}
Unless otherwise noted, we evaluate on the DOTA validation
sets and the DIOR-R test set. To ensure a fair comparison, we report results using only the EMA HBox head across all main experiments. Across the settings in \cref{fig:quantitative} and \cref{tab:main}, fusing all three heads via uniform weighted boxes fusion~\cite{wbf} yields an average gain of $+0.98$ AP$_{50}$ (ranging from $-0.18$ to $+1.99$), indicating that the auxiliary heads provide complementary detections; per-setting results are provided in Tab.~\ref{tab:supp_heads} (Sec.~\ref{sec:supp_heads}).

\noindent\textbf{Replacing HBoxes with points.}
\Cref{fig:quantitative} compares HBox--point allocations at matched labeled-image coverage on the DOTA-v1.0 validation set, where shaded columns report the HBox-only PWOOD baseline and point-only PWOOD augmented with Point2RBox-v3 modules. Across 10\%, 20\%, and 30\% coverage, point-only PWOOD remains 6.25--10.71 AP$_{50}$ below HBox-only PWOOD. With a 1:1 HBox--point split, CAB-OOD reaches 57.85, 62.82, and 65.36 AP$_{50}$, corresponding to $+0.93$, $-0.11$, and $-0.06$ relative to HBox-only PWOOD, while using HBoxes on only half of the labeled images. A 1:2 split allows further HBox replacement, reaching 65.53 AP$_{50}$ at 30\% coverage versus 65.42 for HBox-only PWOOD, though it falls below this baseline at 10\% and 20\% coverage.

\noindent\textbf{Improving and extending HBox collections.}
Using the same HBox-labeled images as PWOOD (1:0 split), CAB-OOD gains 1.53--2.63 AP$_{50}$ (59.55, 64.78, and 66.95) without additional point annotations. \Cref{fig:teaser}(b) shows that, with HBox coverage fixed at 30\%, adding point annotations on a separate 30\% of images raises the score from 66.95 to 69.67 AP$_{50}$, surpassing full-HBox ABBSPO (69.26) with 40\% fewer annotated images.

\noindent\textbf{Other benchmarks and test set.}
\Cref{tab:main} reports results on the DOTA validation sets and the DIOR-R test set at 20\% and 30\% labeled-image coverage. Across DOTA-v1.5, DOTA-v2.0, and DIOR-R, 1:1 splits remain within 1.18 AP$_{50}$ of HBox-only PWOOD while using HBoxes for only half of the labeled images. At 30\% coverage on DOTA-v2.0, CAB-OOD even surpasses HBox-only PWOOD (41.24 vs.\ 40.27 AP$_{50}$). With the same number of HBox annotations, CAB-OOD improves over PWOOD in all six settings by 0.32--2.56 AP$_{50}$. On the DOTA-v1.0 test set (\cref{tab:dota_test}), the 1:1 split achieves 70.12 AP$_{50}$ versus 71.74 for HBox-only PWOOD. In \cref{tab:repeatability}, CAB-OOD and PWOOD obtain $69.81 \pm 0.37$ and $71.06 \pm 0.40$, respectively.

\begin{figure*}[t]
\centering
\includegraphics[width=1\textwidth]{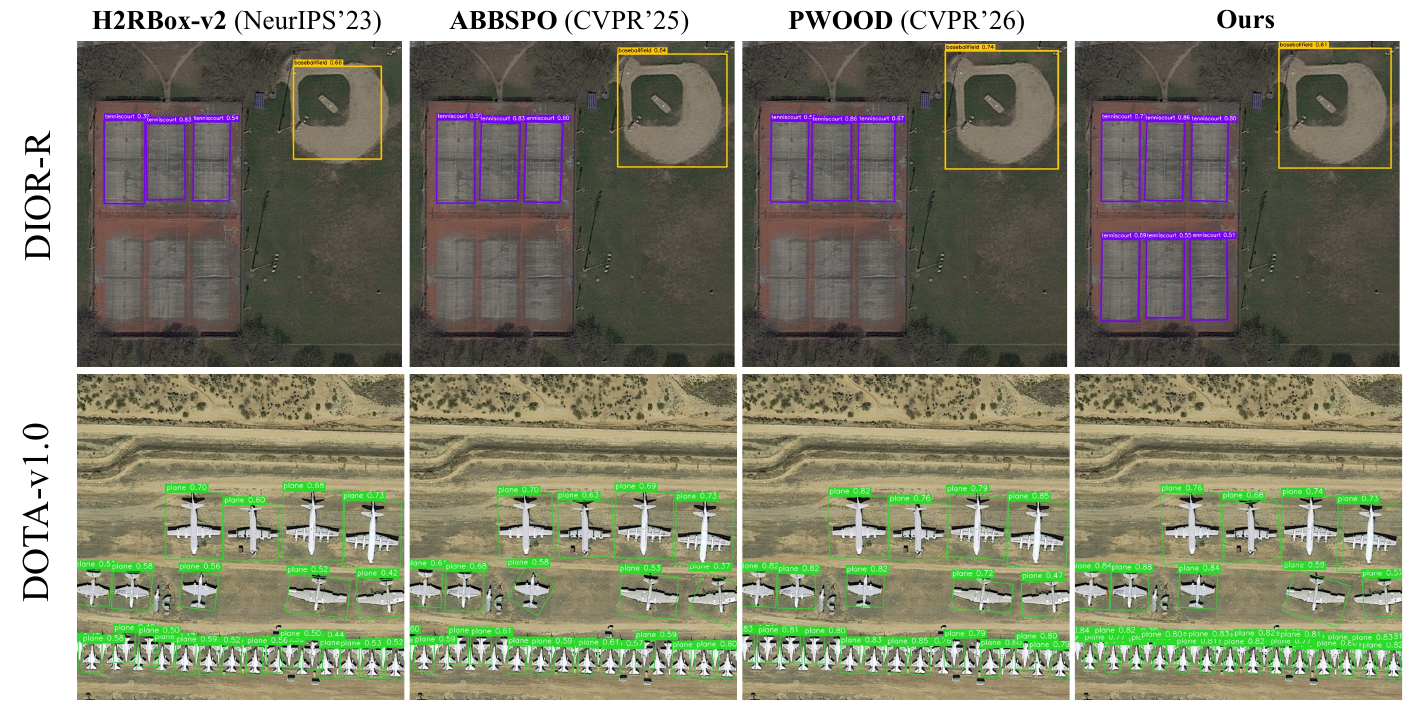}
\vspace{-0.4cm}
\caption{Visual comparison of the full HBox-supervised references (H2RBox-v2 and ABBSPO, 100\% HBox), the PWOOD baseline (30\% HBox), and our method (15\% HBox + 15\% point).
Results are shown on DIOR-R (top) and DOTA-v1.0 (bottom).}
\label{fig:qualitative}
\vspace{-0.2cm}
\end{figure*}

    \noindent\textbf{Qualitative Results.}
\Cref{fig:qualitative} compares CAB-OOD (15\% HBox + 15\% point) against HBox-supervised H2RBox-v2 and ABBSPO, and PWOOD (30\% HBox), on identical crops. In the DIOR-R scene, the baselines detect the upper row of tennis courts, whereas our method identifies all courts. In the DOTA-v1.0 scene, where small aircraft are tightly parked along the bottom row with overlapping boundaries, the baselines miss several instances, while our method detects them consistently across the row. Across both scenes, our method recovers missed objects in densely packed regions using HBoxes on only 15\% of the images.

\subsection{Analysis}
\label{sec:Analysis}

\begin{table}[t]
\caption{Module ablation of CAB-OOD on DOTA-v1.0 val (10\% HBox, 10\% point). Modules are added cumulatively from top to bottom; each column gives the best AP$_{50}$ of that head.}
\vspace{-0.2cm}
\centering
\footnotesize
\setlength{\tabcolsep}{3.0pt}
\renewcommand{\arraystretch}{1.08}
\resizebox{\columnwidth}{!}{%
\begin{tabular}{@{}cc|*{3}{w{c}{1.05cm}}@{}}
\toprule
\textbf{Cross-Annotation} &
\textbf{Unified RBox} &
\textbf{HBox} & \textbf{Point} & \textbf{Unified} \\
\textbf{Supervision} &
\textbf{Bootstrapping} &
\textbf{Head} & \textbf{Head} & \textbf{Head} \\
\midrule
--           & --           & 62.10 & 54.30 & -- \\
$\checkmark$ & --           & 61.78 & 61.10 & -- \\
\rowcolor{gray!20}
$\checkmark$ & $\checkmark$ & \textbf{62.82} & \textbf{61.92} & \textbf{62.68} \\
\bottomrule
\end{tabular}%
}
\label{tab:ablation}
\end{table}

\begin{table}[t]
\vspace{-4pt}
\caption{Compatibility with different HBox learners on the DOTA-v1.0 validation set (AP$_{50}$). The HBox + Point rows show joint training with Point2RBox-v3, and the 100\% HBox row lists the results reported in previous work~\cite{ABBSPO}.}
\vspace{-0.3cm}
\centering
\small
\setlength{\tabcolsep}{3.5pt}
\renewcommand{\arraystretch}{1.15}
\resizebox{\columnwidth}{!}{%
\begin{tabular}{@{}cc|ccc|ccc@{}}
\toprule
\multicolumn{2}{c|}{\textbf{Labeled (\%)}} &
\multicolumn{3}{c|}{\textbf{w/ H2RBox-v2}} &
\multicolumn{3}{c}{\textbf{w/ ABBSPO}} \\
HBox & Point & HBox & Point & Unified & HBox & Point & Unified \\
\midrule
100 & 0  & 67.69 & --    & --             & 69.26 & --    & --             \\
50  & 50 & 64.12 & 65.22 & 65.63          & 64.20 & 65.89 & \textbf{66.17} \\
30  & 70 & 63.28 & 65.88 & \textbf{66.31} & 63.50 & 65.11 & 65.68 \\
\bottomrule
\end{tabular}%
}
\label{tab:hbox_learner}
\end{table}

\noindent\textbf{Ablation Study.}
\Cref{tab:ablation} adds modules cumulatively.
In the joint baseline, the HBox and Point heads share a backbone without supervision exchange.
Cross-Annotation Supervision raises the Point head from 54.30 to 61.10 while maintaining comparable HBox performance (61.78).
Adding Unified RBox Bootstrapping forms the full CAB-OOD, further improving the HBox head to 62.82 and yielding a Unified head of 62.68, while the Point head remains strong at 61.92.
Overall, the two modules improve the Point head by 7.62 AP$_{50}$ over the joint baseline.

We further ablate Cross-Annotation Supervision and feedback to the Point learner: removing Cross-Annotation Supervision substantially degrades the Point and Unified heads, while enabling feedback leads to a faster increase in Point-head performance during training.
For fair comparison, CAB-OOD outperforms mixed-label PWOOD~\cite{PWOOD} with PLA and PGDM~\cite{Point2RBox-v3} under the same annotation allocation.
Detailed learning curves and quantitative results for these experiments are provided in Secs.~\ref{sec:supp_mixed} and~\ref{sec:supp_ablation}.

\noindent\textbf{Compatibility with different HBox learners.}
\Cref{tab:hbox_learner} evaluates our framework with H2RBox-v2 or ABBSPO as the HBox learner, keeping Point2RBox-v3 as the Point learner. Here every training image carries an HBox or point annotation, so models are trained for 14.4k iterations without unlabeled images, EMA teachers, or $\mathcal{L}_{\text{GO}}$ (details in Sec.~\ref{sec:supp_compatibility}). With either HBox learner and either annotation split, the Unified head exceeds the stronger of the HBox and Point heads by 0.28--0.57 AP$_{50}$, indicating that the supervision exchange does not depend on a particular HBox learner.

%% file: sec/5_conclusion.tex
\section{Conclusion}

We presented CAB-OOD, a framework that jointly learns from separately annotated HBox and point collections and unlabeled images. Cross-Annotation Supervision transfers HBox-constrained geometry to the Point learner and point-derived classification supervision to the HBox learner. Unified RBox Bootstrapping trains a Unified RBox head on pseudo-RBox targets from both learners and returns its predictions to the Point learner.

Experiments on the DOTA benchmarks and DIOR-R demonstrate the effectiveness of CAB-OOD under different annotation allocations. The results show that point annotations can replace part of the HBox annotations or supplement an existing HBox-labeled collection. These findings demonstrate the potential of exchanging complementary supervision across separately annotated collections and provide a starting point for extending cross-annotation supervision to a wider range of annotation formats.

%% file: sec/supplementary_splits.tex
\raggedbottom

\begin{table*}[!t]
\centering\small\captionsetup{position=top,skip=4pt}
\caption{Best AP$_{50}$ on the DOTA validation sets and the DIOR-R test set
using the same 30\% labeled splits (Sec.~\ref{sec:supp_mixed_protocol}).
Disjoint image subsets (our main-paper setting) use 15\% HBox-labeled and
15\% point-labeled images, whereas instance-level mixtures use a 1:1
HBox:point allocation within each labeled DOTA patch or DIOR-R image.
$^{\dagger}$\,Our implementation of mixed-label PWOOD~\cite{PWOOD}.}
\label{tab:supp_mixed_ap}
\setlength{\tabcolsep}{6pt}
\renewcommand{\arraystretch}{1.15}
\begin{tabular*}{\linewidth}{@{\extracolsep{\fill}}llccccc@{}}
\toprule
Method & Annotation allocation & Iterations & DOTA-v1.0 & DOTA-v1.5 & DOTA-v2.0 & DIOR-R \\
\midrule
\multirow{2}{*}{PWOOD$^\dagger$} & Disjoint image subsets & 180k & 59.04 & 52.95 & 33.05 & 47.17 \\
 & Instance-level mixtures & 180k & 61.54 & 53.02 & 32.92 & 48.90 \\
\midrule
\multirow{2}{*}{\textbf{CAB-OOD (Ours)}}
 & Disjoint image subsets & 120k
 & 65.36 & \textbf{60.72} & \textbf{41.24} & 59.78 \\
 & Instance-level mixtures & 120k
 & \textbf{65.92} & 60.04 & 38.33 & \textbf{61.73} \\
\bottomrule
\end{tabular*}
\end{table*}

\begin{figure*}[!t]
\centering
\captionsetup{skip=3pt}
\includegraphics[width=.99\linewidth]{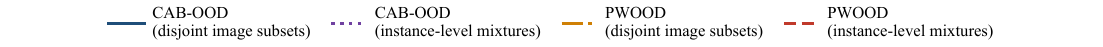}\par

\begin{subfigure}[t]{.99\linewidth}
  \centering
  \captionsetup{position=top,skip=1pt}
  \caption{DOTA-v1.5}\label{fig:supp_mixed_dota15}
  \includegraphics[width=\linewidth]{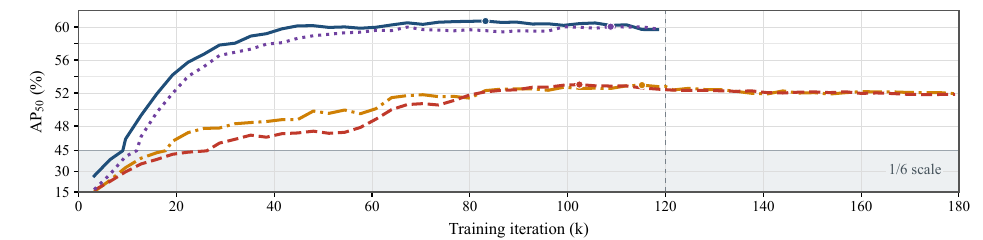}
\end{subfigure}\par\smallskip

\begin{subfigure}[t]{.322\linewidth}
  \centering
  \captionsetup{position=top,skip=1pt}
  \caption{DOTA-v1.0}\label{fig:supp_mixed_dota1}
  \includegraphics[width=\linewidth]{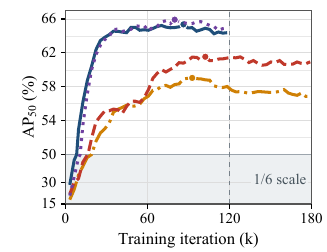}
\end{subfigure}\hfill
\begin{subfigure}[t]{.322\linewidth}
  \centering
  \captionsetup{position=top,skip=1pt}
  \caption{DOTA-v2.0}\label{fig:supp_mixed_dota2}
  \includegraphics[width=\linewidth]{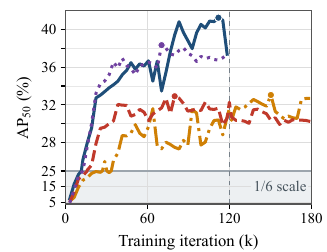}
\end{subfigure}\hfill
\begin{subfigure}[t]{.322\linewidth}
  \centering
  \captionsetup{position=top,skip=1pt}
  \caption{DIOR-R}\label{fig:supp_mixed_dior}
  \includegraphics[width=\linewidth]{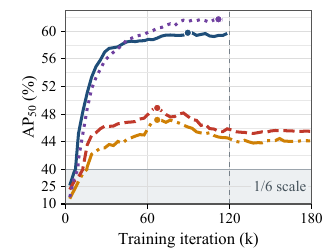}
\end{subfigure}\par
\vspace{0.2cm}
\caption{Learning curves with 30\% labeled images for the CAB-OOD
EMA HBox head and the mixed-label PWOOD EMA teacher.
The solid blue and dash-dotted gold curves show CAB-OOD and PWOOD
with disjoint image subsets, respectively. The dashed red and dotted purple curves show PWOOD and CAB-OOD
with instance-level mixtures, respectively.
Circles mark the best AP$_{50}$ for each curve.
The vertical dashed line marks the end of CAB-OOD training at 120k iterations.
The shaded band compresses the vertical scale linearly by a factor of six.}

\label{fig:supp_mixed_curves}
\end{figure*}
\vspace*{0pt}\newpage\vspace*{0pt}\newpage

\begin{figure*}[!tb]
\centering
\includegraphics[width=.99\linewidth]{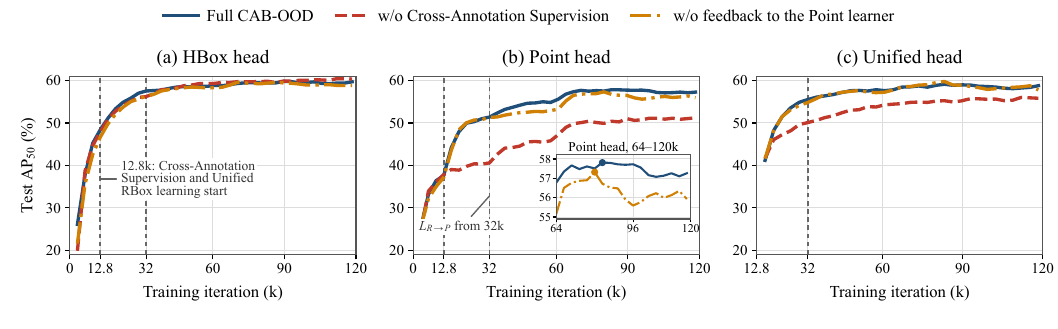}
\caption{DIOR-R test AP$_{50}$ for the EMA HBox, Point, and
Unified RBox heads, using 15\% HBox-labeled and 15\%
point-labeled images. The solid blue, dashed red, and dash-dotted gold curves show
full CAB-OOD, the variant without Cross-Annotation Supervision,
and the variant without feedback to the Point learner, respectively.
For full CAB-OOD, vertical dashed lines mark the start of Unified
RBox learning and Cross-Annotation Supervision at 12.8k, and of
feedback ($\mathcal{L}_{R\to P}$) at 32k. The inset in panel (b)
enlarges the Point-head curves for full CAB-OOD and the no-feedback
variant over 64--120k iterations. Dots mark each curve's best
AP$_{50}$ within this interval.}
\label{fig:supp_dior_ablation}
\end{figure*}

\section{Comparison with Mixed-Label PWOOD}
\label{sec:supp_mixed}
Mixed-label supervision refers to training with both HBox and point
annotations. We compare CAB-OOD with our implementation of mixed-label
PWOOD~\cite{PWOOD} using the same 30\% labeled images
(see Sec.~\ref{sec:supp_training} for point supervision).

\subsection{Protocol}
\label{sec:supp_mixed_protocol}

\smallskip\noindent\textbf{Annotation allocation.}
The main paper uses \emph{disjoint image subsets}: each labeled
image receives one annotation format, and all patches from a DOTA
image inherit that format. We assign HBoxes to 15\% of training images
and points to a separate 15\%.
\emph{Instance-level mixtures} instead assign formats per object: in
each labeled DOTA patch or DIOR-R image, the first half of the
instances in annotation order receive points and the rest receive
HBoxes. Both allocations use the same labeled images and differ only
in how the two formats are distributed. The HBox:point ratio refers to image counts for disjoint subsets and instance counts for instance-level mixtures.

\noindent\textbf{Training setup.}
Mixed-label PWOOD uses a single detection head, with a projection IoU
loss for HBox annotations, and center regression with geometric losses
for point annotations. Progressive label assignment
(Sec.~\ref{sec:supp_training}) updates only the boxes for
point-labeled instances. We train this baseline for 180k iterations
with a base learning rate of $5\times10^{-5}$, reduced by a factor of
10 at 120k and 160k iterations. CAB-OOD trains for 120k iterations
with a constant learning rate of $10^{-4}$ after warm-up.

For CAB-OOD with instance-level mixtures, we assign targets by
annotation type within each image from the HBox stream
(Sec.~\ref{sec:supp_training}). After burn-in, HBox-labeled objects
provide HBox-anchored RBoxes to the Point and Unified heads.
Point-only objects retain point supervision, and the Point teacher
generates their targets for the Unified head. In both views, the
supervised HBox classification loss ignores background locations
within a $3s \times 3s$ square centered on each point-only annotation,
where $s$ is the FPN stride. The square transforms with the view. We still compute
$\mathcal{L}_{P\to H}$ on a separate stream with one point per object.

\subsection{Results}
\Cref{tab:supp_mixed_ap} shows that CAB-OOD outperforms
mixed-label PWOOD by 6.32--12.61 AP$_{50}$ points across the
four datasets when both use disjoint image subsets, and still
scores 3.82--10.88 points higher than PWOOD trained with
instance-level mixtures.
When both methods use this allocation, the gains range from
4.38 to 12.83 AP$_{50}$ points (\cref{fig:supp_mixed_curves}).

\begin{table}[!b]
\centering\small
\captionsetup{position=top,skip=4pt}
\caption{Agreement between the HBox and Point teachers on DOTA-v1.0. To compute shares, we count each matched pair and each unpaired detection once. GT match is the fraction of detections in each teacher-only row that match a ground-truth box.}
\label{tab:supp_teacher_agreement}
\setlength{\tabcolsep}{4pt}
\renewcommand{\arraystretch}{1.15}
\begin{tabular*}{\linewidth}{@{\extracolsep{\fill}}lrrr@{}}
\toprule
Matching outcome & Count & Share & GT match \\
\midrule
Matched pairs & 198,840 & 85.1\% & -- \\
HBox only     & 8,087   & 3.5\%  & 12.7\% \\
Point only    & 26,776  & 11.5\% & 16.4\% \\
\midrule
\textbf{Total} & \textbf{233,703} & \textbf{100\%} & -- \\
\bottomrule
\end{tabular*}
\end{table}

\begin{table*}[!t]
\centering\small
\captionsetup{position=top,skip=4pt}
\caption{Head-wise AP$_{50}$ across the 27 settings in Fig.~3 and Tab.~2
on the DOTA validation sets and the DIOR-R test set.
$\Delta$ denotes WBF AP$_{50}$ minus HBox-head AP$_{50}$ at the best EMA
HBox checkpoint.}
\label{tab:supp_heads}
\setlength{\tabcolsep}{4pt}
\renewcommand{\arraystretch}{1.05}
\begin{tabular*}{\linewidth}{@{\extracolsep{\fill}}lccrrccccc@{}}
\toprule
\multicolumn{3}{c}{Split} & \multicolumn{2}{c}{Labeled images}
 & \multicolumn{3}{c}{Best EMA HBox checkpoint} & \multicolumn{2}{c}{Best per head} \\
\cmidrule(lr){1-3}\cmidrule(lr){4-5}\cmidrule(lr){6-8}\cmidrule(lr){9-10}
Dataset & Labeled (\%) & HBox:point & HBox & Point & HBox & WBF & $\Delta$ & Point & Unified \\
\midrule
\multirow{15}{*}{DOTA-v1.0} & \multirow{5}{*}{10\%} & 1:3 & 35 & 106 & 53.25 & 54.58 & \textcolor{green!45!black}{$+1.33$} & 55.14 & 55.47 \\
 &  & 1:2 & 47 & 94 & 53.95 & 55.44 & \textcolor{green!45!black}{$+1.49$} & 54.41 & 55.10 \\
 &  & 1:1 & 70 & 71 & 57.85 & 58.58 & \textcolor{green!45!black}{$+0.73$} & 58.02 & 58.23 \\
 &  & 2:1 & 94 & 47 & 58.34 & 59.30 & \textcolor{green!45!black}{$+0.96$} & 56.49 & 58.43 \\
 &  & 1:0 & 141 & 0 & 59.55 & 60.64 & \textcolor{green!45!black}{$+1.09$} & 59.16 & 59.95 \\
\cmidrule(lr){2-10}
 & \multirow{5}{*}{20\%} & 1:3 & 70 & 212 & 60.73 & 62.31 & \textcolor{green!45!black}{$+1.58$} & 61.18 & 61.65 \\
 &  & 1:2 & 94 & 188 & 62.01 & 62.58 & \textcolor{green!45!black}{$+0.57$} & 61.21 & 62.31 \\
 &  & 1:1 & 141 & 141 & 62.82 & 63.57 & \textcolor{green!45!black}{$+0.75$} & 61.92 & 62.68 \\
 &  & 2:1 & 188 & 94 & 62.88 & 63.89 & \textcolor{green!45!black}{$+1.01$} & 62.32 & 62.86 \\
 &  & 1:0 & 282 & 0 & 64.78 & 66.11 & \textcolor{green!45!black}{$+1.33$} & 65.15 & 65.47 \\
\cmidrule(lr){2-10}
 & \multirow{5}{*}{30\%} & 1:3 & 106 & 317 & 63.49 & 65.48 & \textcolor{green!45!black}{$+1.99$} & 64.29 & 64.39 \\
 &  & 1:2 & 141 & 282 & 65.53 & 66.75 & \textcolor{green!45!black}{$+1.22$} & 65.72 & 65.51 \\
 &  & 1:1 & 211 & 212 & 65.36 & 66.44 & \textcolor{green!45!black}{$+1.08$} & 64.91 & 64.84 \\
 &  & 2:1 & 282 & 141 & 66.48 & 66.58 & \textcolor{green!45!black}{$+0.10$} & 65.85 & 65.40 \\
 &  & 1:0 & 423 & 0 & 66.95 & 67.67 & \textcolor{green!45!black}{$+0.72$} & 66.67 & 66.48 \\
\midrule
\multirow{4}{*}{DOTA-v1.5} & \multirow{2}{*}{20\%} & 1:1 & 141 & 141 & 58.18 & 58.94 & \textcolor{green!45!black}{$+0.76$} & 57.38 & 57.68 \\
 &  & 1:0 & 282 & 0 & 59.68 & 61.11 & \textcolor{green!45!black}{$+1.43$} & 60.22 & 60.23 \\
\cmidrule(lr){2-10}
 & \multirow{2}{*}{30\%} & 1:1 & 211 & 212 & 60.72 & 61.36 & \textcolor{green!45!black}{$+0.64$} & 59.83 & 59.99 \\
 &  & 1:0 & 423 & 0 & 62.51 & 63.06 & \textcolor{green!45!black}{$+0.55$} & 61.61 & 61.89 \\
\midrule
\multirow{4}{*}{DOTA-v2.0} & \multirow{2}{*}{20\%} & 1:1 & 183 & 183 & 35.32 & 35.14 & $-0.18$ & 34.60 & 34.57 \\
 &  & 1:0 & 366 & 0 & 38.07 & 38.54 & \textcolor{green!45!black}{$+0.47$} & 36.78 & 36.61 \\
\cmidrule(lr){2-10}
 & \multirow{2}{*}{30\%} & 1:1 & 274 & 275 & 41.24 & 42.18 & \textcolor{green!45!black}{$+0.94$} & 41.73 & 40.59 \\
 &  & 1:0 & 549 & 0 & 40.77 & 42.40 & \textcolor{green!45!black}{$+1.63$} & 41.42 & 40.33 \\
\midrule
\multirow{4}{*}{DIOR-R} & \multirow{2}{*}{20\%} & 1:1 & 1,172 & 1,173 & 57.09 & 57.72 & \textcolor{green!45!black}{$+0.63$} & 55.32 & 56.44 \\
 &  & 1:0 & 2,345 & 0 & 60.45 & 61.87 & \textcolor{green!45!black}{$+1.42$} & 59.69 & 60.86 \\
\cmidrule(lr){2-10}
 & \multirow{2}{*}{30\%} & 1:1 & 1,758 & 1,760 & 59.78 & 61.05 & \textcolor{green!45!black}{$+1.27$} & 57.81 & 59.11 \\
 &  & 1:0 & 3,518 & 0 & 62.24 & 63.14 & \textcolor{green!45!black}{$+0.90$} & 61.59 & 62.23 \\
\bottomrule
\end{tabular*}
\end{table*}

\section{Ablation Studies}
\label{sec:supp_ablation}
\Cref{fig:supp_dior_ablation} compares three variants using the
same DIOR-R split and training settings (Sec.~\ref{sec:supp_training}),
differing only in the components described below.

\noindent\textbf{Feedback to the Point learner.}
The no-feedback variant disables only $\mathcal{L}_{R\to P}$.
\Cref{fig:supp_dior_ablation}(b) shows that once feedback
starts on unlabeled images at 32k, the Point head in full CAB-OOD
improves faster and maintains higher AP$_{50}$ than in this variant.

\smallskip\noindent\textbf{Cross-Annotation Supervision.}
This ablation disables $\mathcal{L}_{H\to P}$ and $\mathcal{L}_{P\to H}$
and removes HBox-anchored RBoxes $r^H$ from the Point learner's label
assignment. Instead, the Point learner uses standard point supervision
on HBox centers, including progressive label assignment.
The Unified head still trains on $r^H$ and $r^P$ from labeled images
and on both teachers' pseudo-RBoxes from unlabeled images.
Point-learner feedback starts at 32k as in the full model.
As shown in \cref{fig:supp_dior_ablation}(b,c),
Cross-Annotation Supervision improves AP$_{50}$ for the Point
and Unified heads, while the HBox-head curves in
\cref{fig:supp_dior_ablation}(a) remain comparable across
the three variants.

\section{Teacher Agreement on Unlabeled Images}
\label{sec:supp_disagreement}
The Unified head computes separate losses for the HBox and Point
teachers' targets on unlabeled images (Sec.~3.3), where discrepancies
between the two target sets can cause conflicting foreground/background
assignments. We therefore compare their pseudo-RBoxes on 13,924 unlabeled
DOTA-v1.0 patches (10\% labeled images, 1:3 HBox:point), using the
best EMA HBox checkpoint at 102.4k and the confidence threshold and
NMS settings in Sec.~\ref{sec:supp_training}.
Within each class, we pair detections one-to-one in descending
rotated IoU order ($\mathrm{IoU}\geq 0.5$) and apply the same class
and IoU criteria for ground-truth matching.
This cross-teacher matching is used solely for analysis.

Matched pairs account for 85.1\% of the total in~\cref{tab:supp_teacher_agreement}, with a mean rotated IoU of 0.856. The minimum angle difference modulo $90^\circ$ has a median of $1.29^\circ$ and a 90th percentile of $4.12^\circ$, excluding the
orientation-ambiguous classes in  Sec.~\ref{sec:supp_training}. The GT match rates for HBox-only and Point-only detections are
12.7\% and 16.4\%, respectively.

\section{Inference Protocol and Head-wise Results}
\label{sec:supp_heads}
Following PWOOD~\cite{PWOOD}, we select checkpoints by DOTA validation
or DIOR-R test AP$_{50}$. CAB-OOD uses the EMA HBox head at its best
checkpoint for the single-head comparisons in Figs.~1(b) and~3
and Tabs.~2--4. We fuse the three heads at the same checkpoint and
report the Point and Unified heads at their respective best checkpoints.
\Cref{tab:supp_heads}
gives these results for the 27 settings in Fig.~3 and Tab.~2.

We use class-wise weighted boxes fusion (WBF)~\cite{wbf} with equal
head weights and the default confidence rescaling. Each group is
formed around the highest-scoring remaining box using a rotated IoU
threshold of 0.5. Before confidence-weighted averaging, we align
angles to that box modulo $180^\circ$, swapping side lengths and
shifting the angle by $90^\circ$ when this reduces the difference.
WBF improves AP$_{50}$ in 26 of 27 settings, averaging $+0.98$ points
over the HBox head (range $-0.18$ to $+1.99$).

\section{Implementation Details}
\label{sec:supp_impl}
\subsection{Training Settings}
\label{sec:supp_training}
We derive HBox annotations from the axis-aligned enclosures of
the ground-truth RBoxes and point annotations from their centers.

\noindent\textbf{Batch composition.}
We train on two GPUs. Each CAB-OOD batch per GPU contains one HBox
input, two point inputs drawn from the point-input stream,
and one unlabeled image. The point-input stream samples point-labeled
images in the disjoint setting, HBox-labeled images (using box centers)
in HBox-only runs, and the shared labeled pool in instance-level runs
(Sec.~\ref{sec:supp_mixed_protocol}). The Point
learner also trains on the HBox input using HBox-anchored targets after
burn-in (Sec.~\ref{sec:supp_targets}). Mixed-label PWOOD uses two
labeled images and one unlabeled image per GPU.

\smallskip\noindent\textbf{Optimization and schedule.}
We evaluate every 3.2k iterations. Both methods warm up the learning
rate linearly from one third of the base rate over the first 500
iterations; CAB-OOD then keeps it constant at $10^{-4}$. EMA updates
start at 3.2k with momentum 0.9996. After the default 12.8k burn-in,
CPF and HBox-to-Point geometry supervision start, while the weights of
$\mathcal{L}_{P\to H}$, $\mathcal{L}_{\mathrm{RBox}}$, and
$\mathcal{L}_{\mathrm{GO}}$ ramp linearly to the values in Sec.~3.4 by
25.6k (6.4k burn-in and 12.8k ramp end for the DOTA-v1.0 10\% 1:1 run
in Fig.~3). Feedback to the Point learner ($\mathcal{L}_{R\to P}$)
starts at 32k.

\smallskip\noindent\textbf{Point supervision.}
For both CAB-OOD and mixed-label PWOOD, we configure progressive
label assignment (PLA) and prior-guided dynamic mask loss (PGDM)
according to the dataset-specific settings in the official
Point2RBox-v3~\cite{Point2RBox-v3} implementation.
For DOTA-v2.0, we extend the DOTA configuration to 18 classes.
Both methods use watershed boxes for PLA until 60k and then switch to
their model predictions on all datasets.

\smallskip\noindent\textbf{Unlabeled views and orientation targets.}
For Unified RBox learning on unlabeled images, the HBox and Point
teachers independently filter pseudo-RBoxes on the weakly augmented
view using a confidence threshold of 0.3 and class-wise rotated NMS
at IoU 0.1, and map them to the strongly augmented student view and
its geometrically transformed counterpart (sampled as in
Point2RBox-v3~\cite{Point2RBox-v3}). For $\mathcal{L}_{\mathrm{GO}}$~\cite{gradorient}, we estimate pseudo-angles
inside $1.2\times$-enlarged Point-teacher pseudo-RBoxes on the weakly
augmented view. We omit $\mathcal{L}_{\mathrm{GO}}$ and ignore
feedback angles for orientation-ambiguous classes (DOTA: baseball
diamond, storage tank, roundabout; DIOR-R: baseball field, chimney,
golf field, stadium, storage tank, windmill).

\subsection{Target Construction and Feedback Losses}
\label{sec:supp_targets}

\noindent\textbf{HBox-anchored RBoxes.}
Using the notation of Sec.~3.2, we take
$(\hat{w}, \hat{h}, \hat{\theta})$ from the HBox teacher at the assigned
location nearest the annotated HBox center, with $\hat{\theta} = 0$
for orientation-ambiguous classes (Sec.~\ref{sec:supp_training}).
Let $d = \cos(2\hat{\theta})$. For $|d| \ge 0.1$, we obtain the side
lengths by inverting Eq.~(1):
\begin{equation}
  \begin{aligned}
    w &= \frac{\bar{w}\,|\cos\hat{\theta}| - \bar{h}\,|\sin\hat{\theta}|}{d},\\[2pt]
    h &= \frac{\bar{h}\,|\cos\hat{\theta}| - \bar{w}\,|\sin\hat{\theta}|}{d}.
  \end{aligned}
  \label{eq:supp_anchor_exact}
\end{equation}
For near-diagonal orientations ($|d| < 0.1$), the inversion in
Eq.~(\ref{eq:supp_anchor_exact}) is ill-conditioned.
We instead keep the teacher's aspect ratio and fit its scale to the
annotated HBox by least squares:
\begin{equation}
  (w, h) = (k\hat{w},\, k\hat{h}), \quad
  k = \frac{a\,\bar{w} + b\,\bar{h}}{a^{2} + b^{2}},
  \label{eq:supp_anchor_scale}
\end{equation}
where $(a, b)$ are the width and height of the teacher box's axis-aligned
enclosure, given by Eq.~(1) with $(\hat{w}, \hat{h}, \hat{\theta})$.
When no teacher location is assigned, or either resulting side length
is at most one pixel, we fall back to the annotated HBox with zero
rotation.
After burn-in, we recompute $r^H$ at every iteration from the current
EMA HBox teacher for each HBox input.
The Point learner uses $r^H$ with stop-gradient
for label assignment and $\mathcal{L}_{H\to P}$.
PLA refines the pseudo-RBoxes for point-labeled instances and leaves
$r^H$ unchanged.

\begin{table*}[!tb]
\centering\small
\captionsetup{position=top,skip=4pt}
\setlength{\tabcolsep}{4pt}
\renewcommand{\arraystretch}{1.13}
\caption{Training image counts by annotation type. Percentages are relative
to all training images. Parentheses give total DOTA patch counts (including empty patches).  $^*$Validation images.}
\label{tab:supp_split_counts}

\textbf{(a) DOTA-v1.0 splits (10\%--30\%, Fig.~3)}\par\smallskip
\begin{tabular*}{\linewidth}{@{\extracolsep{\fill}}lrrrrrr@{}}
\toprule
\multirow{2}{*}{HBox:point} &
\multicolumn{2}{c}{10\% (141 images)} &
\multicolumn{2}{c}{20\% (282 images)} &
\multicolumn{2}{c}{30\% (423 images)} \\
\cmidrule(lr){2-3}\cmidrule(lr){4-5}\cmidrule(lr){6-7}
 & HBox & Point & HBox & Point & HBox & Point \\
\midrule
1:3 & 35 (389) & 106 (1,436) & 70 (825) & 212 (2,471) & 106 (1,343) & 317 (3,442) \\
1:2 & 47 (529) & 94 (1,296) & 94 (1,142) & 188 (2,154) & 141 (1,825) & 282 (2,960) \\
1:1 & 70 (825) & 71 (1,000) & 141 (1,825) & 141 (1,471) & 211 (2,542) & 212 (2,243) \\
2:1 & 94 (1,142) & 47 (683) & 188 (2,242) & 94 (1,054) & 282 (3,296) & 141 (1,489) \\
1:0 & 141 (1,825) & 0 (0) & 282 (3,296) & 0 (0) & 423 (4,785) & 0 (0) \\
\midrule
Unlabeled & \multicolumn{2}{c}{1,270 (13,924)} & \multicolumn{2}{c}{1,129 (12,453)} & \multicolumn{2}{c}{988 (10,964)} \\
\bottomrule
\end{tabular*}

\par\medskip
\textbf{(b) DOTA-v1.0 splits (50\%--100\%, Fig.~1(b) and Tabs.~3, 4, 6)}\par\smallskip
\begin{tabular*}{\linewidth}{@{\extracolsep{\fill}}llrrr@{}}
\toprule
Labeled & Experiment & HBox & Point & Unlabeled \\
\midrule
50\% & \multirow{2}{*}{Improving and extending HBox collections (Fig.~1(b))} & 423 & 282 & 706 \\
60\% & & 423 & 423 & 565 \\
\midrule
\multirow{3}{*}{100\%} & DOTA-v1.0 test set (Tabs.~3 and 4) & 705 & 706 & 458$^*$ \\
\cmidrule(lr){2-5}
 & \multirow{2}{*}{Compatibility with different HBox learners (Tab.~6)} & 705 & 706 & 0 \\
 & & 423 & 988 & 0 \\
\bottomrule
\end{tabular*}

\par\medskip
\textbf{(c) DOTA-v1.5, DOTA-v2.0, and DIOR-R splits (20\%--30\%, Tab.~2)}\par\smallskip
\begin{tabular*}{\linewidth}{@{\extracolsep{\fill}}lcrrrrrr@{}}
\toprule
\multirow{2}{*}{Dataset} & \multirow{2}{*}{HBox:point}
 & \multicolumn{3}{c}{20\%} & \multicolumn{3}{c}{30\%} \\
\cmidrule(lr){3-5}\cmidrule(lr){6-8}
 & & HBox & Point & Unlabeled & HBox & Point & Unlabeled \\
\midrule
\multirow{2}{*}{DOTA-v1.5}
 & 1:1 & 141 (1,825) & 141 (1,471) & \multirow{2}{*}{1,129 (12,453)}
       & 211 (2,542) & 212 (2,243) & \multirow{2}{*}{988 (10,964)} \\
 & 1:0 & 282 (3,296) & 0 (0) & & 423 (4,785) & 0 (0) & \\
\midrule
\multirow{2}{*}{DOTA-v2.0}
 & 1:1 & 183 (1,902) & 183 (3,158) & \multirow{2}{*}{1,464 (19,091)}
       & 274 (2,827) & 275 (4,015) & \multirow{2}{*}{1,281 (17,309)} \\
 & 1:0 & 366 (5,060) & 0 (0) & & 549 (6,842) & 0 (0) & \\
\midrule
\multirow{2}{*}{DIOR-R}
 & 1:1 & 1,172 & 1,173 & \multirow{2}{*}{9,380}
       & 1,758 & 1,760 & \multirow{2}{*}{8,207} \\
 & 1:0 & 2,345 & 0 & & 3,518 & 0 & \\
\bottomrule
\end{tabular*}
\end{table*}

\smallskip\noindent\textbf{Feedback to the Point learner.}
On each unlabeled image, after class-wise rotated NMS at IoU 0.1,
we retain Unified-teacher detections with confidence at least 0.3
and map them to both student views. We select positive locations using the Point learner's label
assignment~\cite{Point2RBox-v3}. For each view $v$, let $\mathcal{I}_v$ be the set of positive locations and $\hat{s}_i$ the confidence of the detection assigned to location $i$.
The feedback loss and its per-location terms are
\begin{equation}
  \begin{aligned}
    \mathcal{L}_{R\to P}
      &= \sum_{v=1}^{2} \frac{1}{Z_v}
         \sum_{i\in\mathcal{I}_v} \hat{s}_i
         \bigl(\ell_{\mathrm{cls},i} + \ell_{\mathrm{reg},i}\bigr),\\
    Z_v
      &= \max\Bigl\{1,\ \sum_{i\in\mathcal{I}_v}\hat{s}_i\Bigr\},\\[4pt]
    \ell_{\mathrm{cls},i}
      &= \sum_c (p_{ic} - y_{ic})^2\,
         \mathrm{BCE}(p_{ic}, y_{ic}),\\
    \ell_{\mathrm{reg},i}
      &= -\log u_i.
  \end{aligned}
  \label{eq:supp_feedback}
\end{equation}
Here $p_{ic}$ is the predicted probability of class $c$ at location $i$.
The soft target $y_{ic}$ equals $\hat{s}_i$ for the assigned class and zero
otherwise, following the quality focal form~\cite{QFL}.
The term $u_i$ is the rotated IoU between the prediction and its
Unified-teacher target. For orientation-ambiguous classes, we set both box
angles to zero before computing $u_i$.

\subsection{Compatibility with Different HBox Learners}
\label{sec:supp_compatibility}
The mixed-label rows in Tab.~6 report results from all three heads under a
labeled-only protocol without EMA teachers or $\mathcal{L}_{\mathrm{GO}}$.
We train on two GPUs for 14.4k iterations (evaluated every 1.2k), with one
HBox input and three point inputs per GPU and a base learning rate of
$5\times10^{-5}$, reduced by a factor of 10 at 9.6k and 13.2k. Targets are built from model predictions with stop-gradient. HBox-to-Point geometry
supervision starts at 1.6k, while the weights of $\mathcal{L}_{P\to H}$
and $\mathcal{L}_{\mathrm{RBox}}$ ramp linearly from 1.6k to 3.2k. From
3.9k onward, the Unified head supplies feedback to the Point learner in
both views of HBox- and point-labeled images, and PLA switches to model
predictions at 7.2k.

\section{Training Splits and Evaluation Sets}
\label{sec:supp_data}

\subsection{Training Splits}
\label{sec:supp_splits}
For Fig.~3 and Tab.~2, we use the SOOD~\cite{SOOD} labeled-image lists adopted by PWOOD~\cite{PWOOD} for DOTA-v1.0 and v1.5, and PWOOD's released lists for DOTA-v2.0 and DIOR-R. Below, we summarize the disjoint split procedures after sorting each list numerically by image ID.

\smallskip\noindent\textbf{DOTA-v1.0 and DOTA-v1.5.}
We use a single ordering of the nested SOOD lists so that larger
HBox allocations retain the HBox images from smaller allocations.
We take the even-position group (second, fourth, and so on) followed by the odd-position group from the 10\% list, then repeat this for the 20\% additions. The 30\% additions form the fifth group. We shuffle each group with seed~42
and concatenate them in this order. The first three group
boundaries give the HBox counts for the 1:1 settings (70, 141,
and 211). Within each labeled subset, we assign HBoxes in this
order up to the count in Tab.~\ref{tab:supp_split_counts} and
points to the rest.

For the 50\% and 60\% DOTA-v1.0 splits in Fig.~1(b), we assign
HBoxes to the 423 images in the SOOD 30\% list. Using seed~42,
we sample 564 IDs without replacement from the remaining 988
numerically sorted IDs. The 50\% and 60\% splits use the first
282 and 423 sampled IDs for point labels, respectively.
With 100\% labeled images, the 705-HBox split assigns HBoxes
to all images labeled in the 50\% split. The 423-HBox split
in Tab.~6 assigns HBoxes to the SOOD 30\% list. In both splits,
the remaining training images receive points.

\smallskip\noindent\textbf{DOTA-v2.0 and DIOR-R.}
For DOTA-v2.0 at a 1:1 ratio, we assign HBoxes to images at
even positions in the 20\% list. The 30\% split retains these
HBox assignments and applies the same rule to the numerically
sorted IDs added at 30\%. The remaining labeled images receive
points.

For the DIOR-R 1:1 splits, we partition PWOOD's released lists
by image ID modulo 20. The HBox remainders are $\{0,10\}$
in the 20\% list and $\{0,10,11\}$ in the 30\% list. All other
images in each list receive points.

\subsection{Evaluation Sets}
\label{sec:supp_eval}
For DOTA validation, we evaluate on non-empty  \mbox{$1024\times1024$} patches
(200-pixel overlap): 3,066 patches on DOTA-v1.0 and 3,411 patches on
DOTA-v1.5 (from the 458 validation images), and 642 patches on
DOTA-v2.0 (from the 135 validation images added in v2.0).
On DIOR-R, we evaluate on all 11,738 whole $800\times800$ test images.

\smallskip\noindent\textbf{DOTA-v1.0 test submissions.}
The CAB-OOD result in Tab.~3 uses training seed 42; Tab.~4 reports runs with
seeds 42--46 for both methods.